\documentclass[conference]{IEEEtran}
\IEEEoverridecommandlockouts

\usepackage{amsmath,amsfonts,amssymb}
\usepackage{array}
\usepackage{textcomp}
\usepackage{stfloats}
\usepackage{url}
\usepackage{multirow}
\usepackage{graphicx}
\usepackage{cite}
\usepackage{booktabs}
\usepackage[table]{xcolor}
\usepackage{microtype}
\usepackage{mathtools}
\usepackage{hyperref}

\renewcommand{\arraystretch}{1.0}
\begin{document}

\title{Spatially Grounded Affordance Conditioning for Instruction-Guided 6-DoF Grasping}

\author{
    Xiaodong Li,
    Guohui Tian,
    Heng Liu,
    Yongcheng Cui,
    Xuyang Shao,
    and Mengyang Zhang
    \thanks{This work was supported by the National Natural Science Foundation of China under Grant 62273203, the National Key R\&D Program of China under Grant 2018YFB1307101, and the Taishan Scholars Program of Shandong Province (ts201511005). \textit{(Corresponding author: Guohui Tian.)}}
    \thanks{Xiaodong Li, Guohui Tian, and Xuyang Shao are with the School of Control Science and Engineering, Shandong University, Jinan 250061, China (e-mail: lixd@mail.sdu.edu.cn; g.h.tian@sdu.edu.cn).}
    \thanks{Heng Liu is with the Department of Robotics and Institute of Artificial Intelligence and Brain Sciences, University of Macau, Macau 999078, China.}
    \thanks{Yongcheng Cui and Mengyang Zhang is with the School of Mathematics and Statistics, Shandong Normal University, Jinan 250014, China.}
}
\maketitle

\begin{abstract}
Instruction-guided 6-DoF grasping requires translating task-level intent into grasps that are geometrically feasible and functionally appropriate. A task instruction states what the user wants, but does not necessarily specify the functional interaction or object part that a grasp generator must realize. We study \emph{spatially grounded affordance conditioning}, which resolves image-instruction evidence into a compact, action-resolvable condition before geometric realization. In a staged perception-to-grasping system, semantic correctness alone does not show that the condition is supported by task-relevant spatial evidence, transferring masks or dense visual features carries source-view coordinates into the 3D stage. Our framework derives affordance-part predictions from class-specific activation maps (CAMs) constrained by interaction-mask localization and consistency objectives, tying semantic selection to its supporting spatial evidence. Only the selected condition's coordinate-free identity is mapped to canonical affordance text and passed to the Affordance-Guided Pose Estimation Network (AGPENet). AGPENet re-grounds this condition on the target point cloud before conditional diffusion generates task-compatible 6-DoF grasps. Controlled experiments isolate spatial supervision, evidence-selector coupling, 3D re-grounding, and diffusion conditioning. Under the aligned 3DAP protocol, AGPENet improves mAcc from 59.26\% to 68.66\% over 3DAPNet and increases grasp coverage from 44.63\% to 57.07\%. Matched real-robot experiments on a UR3 across four manipulation tasks increase end-to-end success from 27.5\% to 87.5\%. These results support grounded condition formation and target-frame re-grounding as an effective semantic-to-geometric interface for instruction-guided grasping. We provide an anonymized implementation for reproducibility at: \nolinkurl{https://anonymous.4open.science/r/Spatially-Grounded-Affordance-Conditioning-C6F3/README.md}

\end{abstract}


\section{Introduction}

Instruction-guided 6-DoF grasping must bridge task-level semantic intent and geometric execution. Given an RGB image and task instruction, the robot must infer the intended interaction and relevant object part, then realize them as a feasible 6-DoF grasp. For example, ``Hand me the knife'' specifies a handover task, but grasp generation needs a more action-resolvable condition such as ``Hold Blade.'' The same object may require different contacts for handover, carrying, pouring, lifting, or opening, so a mechanically stable grasp may still be task-inappropriate. Geometry-centric methods model grasp feasibility and multimodal poses \cite{mousavian20196}\cite{sundermeyer2021contact}\cite{fang2023anygrasp}\cite{ryu2024diffusion}, language- and task-conditioned methods incorporate semantic knowledge or free-form instructions \cite{murali2021same}\cite{tang2023graspgpt}\cite{nguyen2024language}\cite{nguyen2024negative}\cite{chu2025graspcot}\cite{deshpande2025graspmolmo}\cite{zhang2026gatgrasp}, affordance-guided methods introduce spatial predictions \cite{chen2022learning}\cite{rashid2023language}\cite{song2025learning}\cite{chen2026enhancing}. These advances leave a central question: \emph{how should a task-level instruction be resolved into a functional condition that a 3D grasp generator can geometrically realize?}

A direct instruction-conditioned 3D model could learn this mapping, but must jointly resolve task intent, identify the relevant functional part, localize that part on the target geometry, and generate a feasible grasp. We instead make the affordance-level interface explicit: the upstream stage determines \emph{what functional interaction should be realized}, while the downstream stage determines \emph{where and how to realize it in 3D}. The intermediate condition should be supported by task-relevant visual evidence, rather than inferred from semantics alone.

\begin{figure}
\centering
\includegraphics[width=\columnwidth]{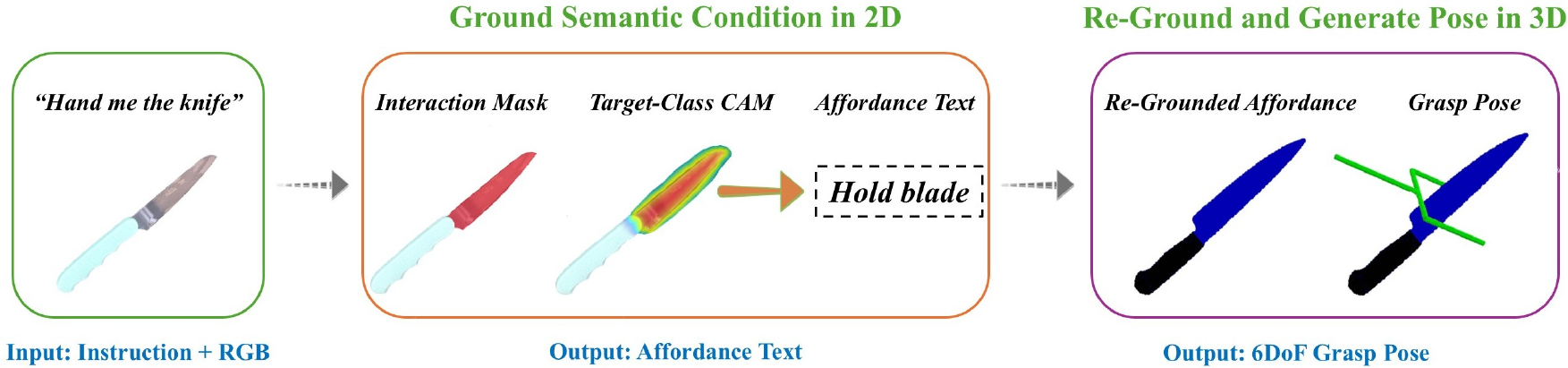}
\caption{Semantic-to-geometric flow for ``Hand me the knife.'' Spatial evidence selects ``Hold Blade,'' only this coordinate-free identity is transferred and re-grounded by AGPENet.}
\label{fig1}
\end{figure}

The remaining question is how to form and transfer this condition. Methods such as 3DAPNet \cite{nguyen2024language} take affordance text as input, so the semantic query is already fixed when 3D grasp generation begins. A staged system must derive that query from image-instruction evidence. In Fig.~\ref{fig1}, ``Hold Blade'' is a compact, action-resolvable condition for ``Hand me the knife,'' yet the phrase does not reveal whether blade evidence supported the decision. An independent classifier can predict the correct symbol from weakly localized evidence, passing a mask or dense image feature retains source-view coordinates. We therefore use a design in which task-relevant spatial evidence determines the affordance condition, while the representation passed downstream remains free of source-frame coordinates.

This design does not assume that masks or dense features are inherently unsuitable interfaces. Our narrower question is whether a compact semantic bottleneck can remain tied to the spatial evidence used to select it and then be re-grounded in the target frame. Accordingly, we evaluate effectiveness in this setting rather than claim universal superiority over other cross-stage representations.

We ask: \emph{how can a task-level instruction be resolved into a transferable, action-resolvable condition grounded in task-relevant spatial evidence without transferring source-image coordinates?} Two requirements follow. First, \emph{grounded formation}: spatial evidence should directly determine semantic selection rather than acting as auxiliary supervision. Second, \emph{coordinate-free transfer and re-grounding}: only the selected semantic identity crosses the stage boundary, and the 3D stage establishes where that identity applies in its own geometric frame. Spatial evidence determines \emph{what} should be realized, while geometry determines \emph{where} and \emph{how} it should be realized.

We instantiate as \emph{spatially grounded affordance conditioning}. The 2D stage jointly processes the RGB image and task instruction to predict an interaction mask and class-specific CAMs, then obtains affordance-part logits by pooling the same spatially supervised CAM fields. The transmitted category is therefore selected from grounded evidence rather than an independent semantic head. The selected category is mapped to canonical text $d=\rho(\hat y)$, while the mask and CAM remain upstream. The Affordance-Guided Pose Estimation Network (AGPENet) receives only $d$ and the target point cloud, re-grounds the condition at the point level, and uses this target-frame support to condition diffusion-based 6-DoF grasp generation.

Our contributions are:
\begin{itemize}
    \setlength\itemsep{0pt}
    \item We formulate the semantic-to-geometric interface in staged instruction-guided 6-DoF grasping: task-level instructions are resolved into action-resolvable affordance conditions selected from task-relevant spatial evidence, without transferring source-image coordinates.
    \item We derive the transmitted affordance-part category from a spatially supervised CAM field. A matched Decoupled multi-task control keeps the spatial objectives fixed and changes only the selector, separating evidence-selector coupling from auxiliary spatial supervision.
    \item We implement coordinate-free transfer and target-frame re-grounding using canonical affordance text and AGPENet. Controlled 2D/3D ablations, a protocol-aligned benchmark, and matched robot trials evaluate the path from condition formation through geometric realization to execution.
\end{itemize}

\section{Related Work}

\textbf{Geometry- and language-conditioned grasping.}
6D-GraspNet, Contact-GraspNet, AnyGrasp, and Diffusion-EDFs model geometric grasp generation \cite{mousavian20196,sundermeyer2021contact,fang2023anygrasp,ryu2024diffusion}. TaskGrasp, GraspGPT, 6D-TGD, Grasp-Anything-6D, GraspCoT, and GraspMolmo add task or language conditioning \cite{murali2021same,tang2023graspgpt,chen2022learning,nguyen2024negative,chu2025graspcot,deshpande2025graspmolmo}. The closest 3D baseline is 3DAPNet \cite{nguyen2024language}, which assumes an externally supplied affordance phrase. Our contribution begins one stage earlier by forming that phrase from spatially supervised image-instruction evidence.

\textbf{Affordance grounding and intermediate representations.}
AffordanceNet, 3D AffordanceNet, OpenAD, and language-guided methods predict functional regions in 2D or 3D \cite{do2018affordancenet,deng20213d,nguyen2023open,li2024laso,zhu2025grounding}, LERF-TOGO, LangPartGPD, and PointAffordanceVLM use grounding for task-oriented grasping \cite{rashid2023language,song2025learning,chen2026enhancing}. SEAM studies action-resolvable representations for manipulation \cite{tang2026rethinking}. We separate \emph{evidence} from \emph{representation}: spatial evidence forms a predefined affordance-part condition, but only its coordinate-free identity is transferred and re-grounded in 3D.

The interface makes interaction-symbol selection explicit before 3D grasping begins, so condition formation can be studied separately from geometric realization. This distinction is central to our evaluation because it allows the source of the transmitted decision to be varied while leaving spatial supervision and downstream execution unchanged under matched experimental settings.

\section{Method}

\subsection{Problem Formulation and Semantic-to-Geometric Flow}

Given an RGB image $I$, instruction $T$, and target-object cloud $X=\{x_i\}_{i=1}^{N}$, the 2D stage predicts an affordance-part class $y$, interaction mask $S$, and CAMs $A$. At inference, the selected class $\hat y$ is mapped to canonical text $d=\rho(\hat y)$. Given $X$ and $d$, the 3D stage predicts point labels $Z=\{z_i\}_{i=1}^{N}$ and grasps $G=\{g^{(m)}\}_{m=1}^{K}$. We write the implemented stage boundary as
\begin{equation}
\begin{split}
p(y,S,A,Z,G\mid I,T,X)
={}&p(y,S,A\mid I,T)\\
&\cdot p(Z,G\mid X,d),\quad d=\rho(y)
\label{eq:factorization}
\end{split}
\end{equation}
The first factor forms the semantic condition from image-instruction evidence, the second receives only $X$ and $d$, establishes its 3D support, and generates grasps. AGPENet never accesses $I$, $T$, $S$, or $A$. The interface therefore separates the \emph{evidence used to make the semantic decision} from the \emph{representation used to carry it}: spatial evidence determines $d$, without encoding source-image coordinates. Re-grounding localizes this evidence-derived condition in $X$ rather than reconstructing the original mask or CAM. Supplied-text generators such as 3DAPNet begin from the second factor with a given $d$, here the first factor produces $d$. Eq.~\eqref{eq:factorization} describes the implemented information flow rather than unrestricted conditional independence, offline paraphrasing lies outside both factors.

The design has two consecutive paths:
\begin{align}
(I,T)&\longrightarrow(F^{\mathrm{att}},\tilde S,A)
\longrightarrow p\longrightarrow\hat y\longrightarrow d
\label{eq:path2d}\\
(d,X)&\longrightarrow\{\tilde p_i,s_i\}_{i=1}^{N}
\longrightarrow\epsilon_\theta\longrightarrow\{g_0^{(m)}\}_{m=1}^{K}
\label{eq:path3d}
\end{align}
The first path converts spatially supervised 2D evidence into a coordinate-free semantic abstraction. The second re-grounds that abstraction in the target point-cloud frame before generating task-compatible 6-DoF grasps. Together, these paths implement the interface requirements introduced in Sec.~I.

\subsection{Spatially Grounded 2D Condition Formation}
\label{sec:2d_grounding}

\begin{figure}[t]
\centering
\includegraphics[width=\columnwidth]{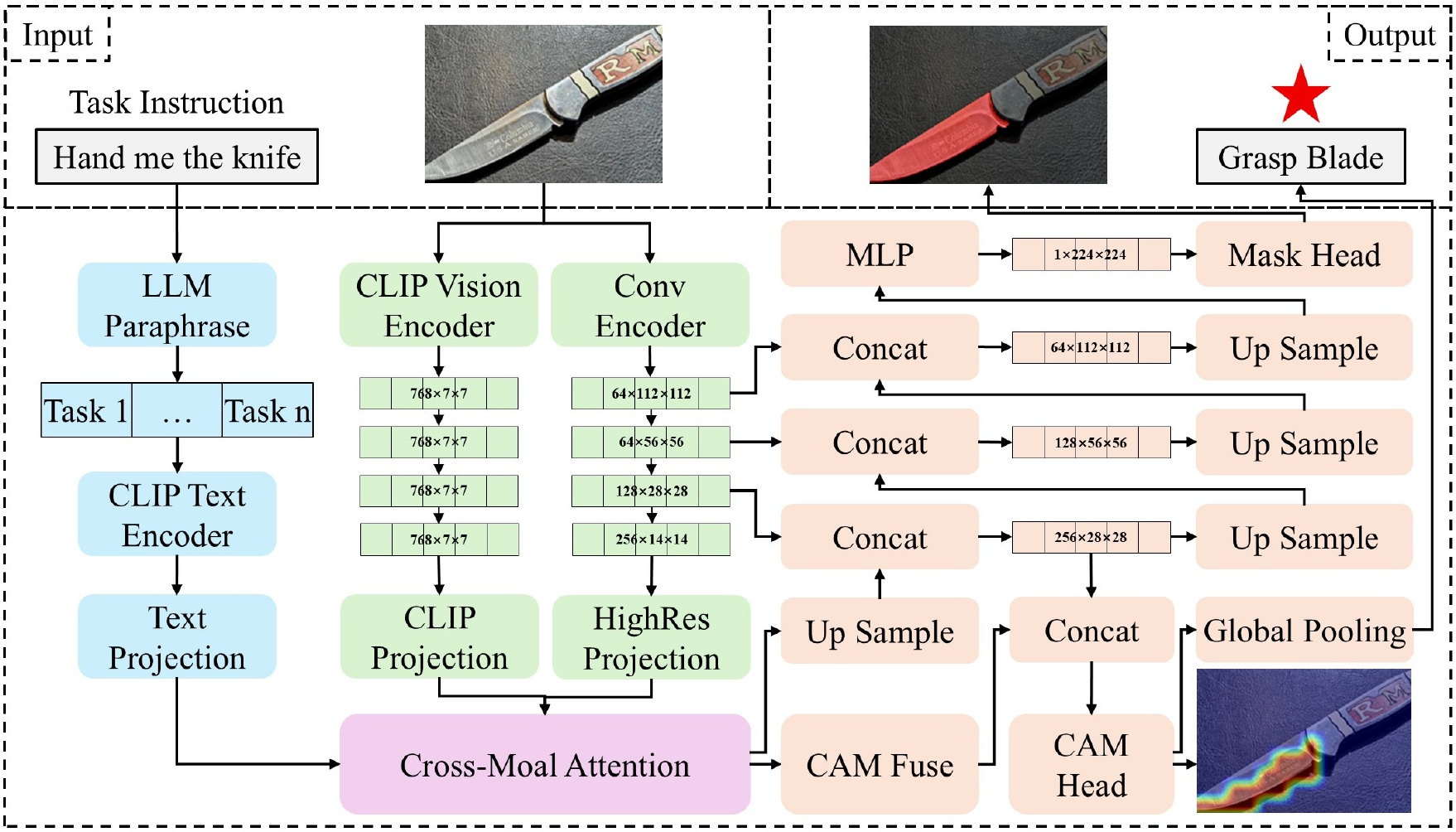}
\caption{Grounded 2D condition formation. Spatially supervised class-specific CAMs both localize evidence and select the transferred category.}
\label{fig2}
\end{figure}

For a $224\times224$ image-instruction pair, the network predicts $S\in[0,1]^{1\times224\times224}$ and $A\in\mathbb{R}^{C\times14\times14}$. The label set $\mathcal Y=\{y_c\}_{c=1}^{C}$ contains training-split affordance-part pairs, excludes object identity, and has $C=|\mathcal Y|$. Channel $A_c$ provides spatial evidence for $y_c$. Because its pooled value selects the cross-stage condition, the spatial objectives constrain the field that determines the transmitted semantics.

\subsubsection{Shared instruction-conditioned encoding}
We use CLIP ViT-B/32 \cite{radford2021learning} as the backbone. A frozen text encoder followed by a learned projection yields $e_T\in\mathbb{R}^{512}$. We fine-tune the visual embeddings, pre-layer normalization, and final six transformer blocks. At $224\times224$, the selected CLIP patch map is $768\times7\times7$. A $1\times1$ projection and bilinear resizing produce $512\times14\times14$ features, fused with the deepest high-resolution feature:
\begin{equation}
F=\psi\!\left([\pi_v(F^{\mathrm{clip}}),F^{\mathrm{hr}}_{14}]\right)
\in\mathbb{R}^{512\times14\times14}
\label{eq:fusion}
\end{equation}
where $\pi_v$ denotes CLIP projection and resizing. Let $V=\operatorname{Flatten}(F)^\top\in\mathbb{R}^{L\times512}$ be the fused spatial tokens with $L=14^2$. Using $Q=W_qe_T\in\mathbb{R}^{d_a}$ and $K=VW_k^{\top}\in\mathbb{R}^{L\times d_a}$, single-query cross-modal attention is
\begin{align}
a&=\operatorname{softmax}\!\left(\frac{KQ}{\sqrt{d_a}}\right)\\
r&=\sum_{\ell=1}^{L}a_\ell V_\ell,\qquad
F^{\mathrm{att}}=F+\operatorname{Broadcast}(r)
\label{eq:2dattn}
\end{align}
where $d_a=256$. Both the mask branch and the class-evidence branch use $F^{\mathrm{att}}$.

\subsubsection{Evidence-derived category formation}
The decoder upsamples $F^{\mathrm{att}}$ through $512\!\rightarrow\!256\!\rightarrow\!128\!\rightarrow\!64$ channels and concatenates projected high-resolution features at 28, 56, and 112 pixels. A final head predicts $\tilde S$, with three auxiliary heads $\{\tilde S_i^{\mathrm{ds}}\}_{i=1}^{3}$ for deep supervision. In parallel, the CAM branch combines the shared semantic feature with the first high-resolution decoding feature to predict $A$. Without an independent classification head, global pooling of each class-specific CAM gives
\begin{equation}
p_c=\frac{1}{H_cW_c}\sum_{u,v}A_{c,u,v},\qquad
\hat y=\arg\max_c p_c,\qquad d=\rho(\hat y)
\label{eq:semantic_interface}
\end{equation}
Thus, the score selecting $d$ comes from the same spatial field regularized against the task-relevant region, rather than a separate classifier.

The 2D objective combines classification, segmentation, target-CAM localization, and mask-to-CAM consistency:
\begin{equation}
\mathcal L_{2\mathrm D}=\lambda_{\mathrm{cls}}\mathcal L_{\mathrm{cls}}
+\lambda_{\mathrm{seg}}\mathcal L_{\mathrm{seg}}
+\lambda_{\mathrm{cam}}\mathcal L_{\mathrm{cam}}
+\lambda_{\mathrm{cons}}\mathcal L_{\mathrm{cons}}
\label{eq:l2d}
\end{equation}
The classification term is $\mathcal L_{\mathrm{cls}}=-\log\operatorname{softmax}(p)_y$. For a ground-truth mask $M$ and generic mask logit $U$,
\begin{align}
\mathcal L_{\mathrm{seg}}&=\ell(\tilde S,M)
+\lambda_{\mathrm{ds}}\sum_{i=1}^{3}\alpha_i
\ell(\operatorname{Up}(\tilde S_i^{\mathrm{ds}}),M)\\
\ell(U,M)&=\operatorname{BCEWithLogits}(U,M)+\operatorname{Dice}(U,M)\notag\\
&\quad+\lambda_b\mathcal L_{\mathrm{bd}}(U,M)\\
\mathcal L_{\mathrm{bd}}(U,M)&=\|\nabla_x\sigma(U)-\nabla_xM\|_1
+\|\nabla_y\sigma(U)-\nabla_yM\|_1
\end{align}
with $\alpha=(0.5,0.3,0.2)$. We min-max normalize the target CAM to $\hat A_y$ and align it with the downsampled mask $M^\downarrow$ using the soft IoU loss
\begin{equation}
\mathcal L_{\mathrm{cam}}=1-
\frac{\langle\hat A_y,M^\downarrow\rangle+\varepsilon}
{\|\hat A_y\|_1+\|M^\downarrow\|_1-
\langle\hat A_y,M^\downarrow\rangle+\varepsilon}
\end{equation}
where $\varepsilon>0$ provides numerical stability. We then apply class-wise softmax, select the ground-truth target channel, resize it, and normalize it spatially. The resulting map $\bar A_y$ is matched to the predicted mask with
\begin{equation}
\mathcal L_{\mathrm{cons}}=\operatorname{MSE}(\sigma(\tilde S),\bar A_y)
\end{equation}
Because the category logits are pooled from $A$, the spatial objectives act directly on the field that selects the condition. The Decoupled control in Sec.~IV tests whether this evidence-selector coupling matters beyond auxiliary spatial supervision.

\subsection{Spatially Grounded, Coordinate-Free Transfer}

After grounded formation, the 2D stage retains $(S,A,\hat y)$ and transfers only $d=\rho(\hat y)$, preserving the evidence-derived semantic identity without source-frame coordinates. Here $\mathcal D$ is the canonical-phrase set accepted by the 3D stage, and $\rho:\mathcal Y\rightarrow\mathcal D$ is a fixed, non-learned lookup with no access to the image, mask, CAM, or geometry. Any error in $\hat y$ propagates unchanged. The construction separates formation evidence from the transfer representation:
\begin{equation}
(S,A,\hat y)\xRightarrow[\text{spatially supervised selection}]{\rho}
 d\xRightarrow[\text{point re-grounding}]{X}(Z,G)
\label{eq:transfer}
\end{equation}
The mask and CAM remain local to condition formation, so no source-image location reaches the 3D stage. Because $d$ contains no pixel coordinates, the downstream model must establish where the evidence-derived condition applies in $X$. This target-frame localization-rather than recovery of the original 2D evidence-is the re-grounding requirement evaluated in Sec.~IV-C and IV-D. The bottleneck preserves no image-to-point correspondence, downstream support must be established anew from the selected condition and target geometry.

\subsection{AGPENet: 3D Re-grounding and Pose Generation}

\begin{figure}[t]
\centering
\includegraphics[width=0.99\columnwidth]{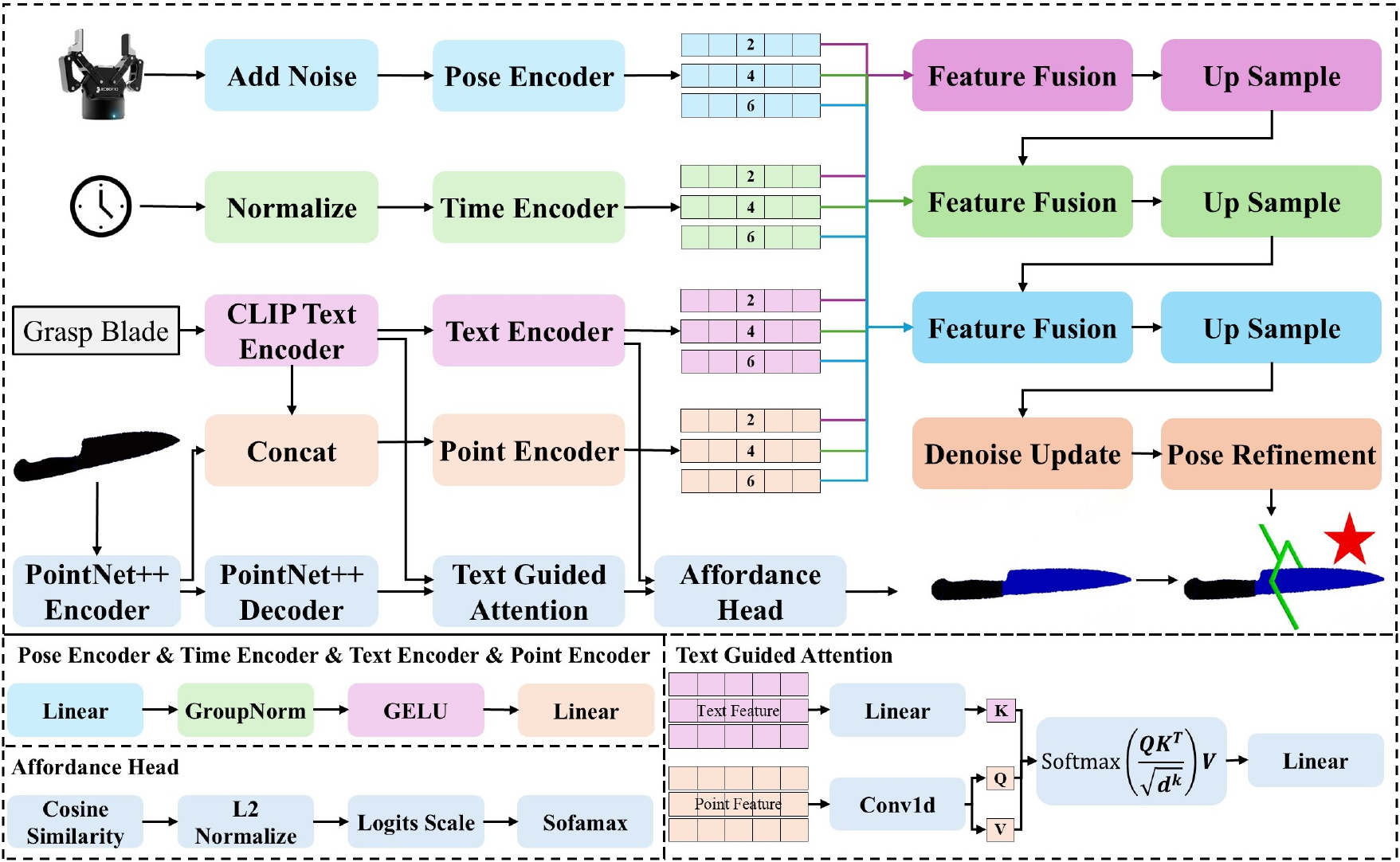}
\caption{AGPENet re-grounds canonical affordance text on the target cloud and uses hierarchical conditioning for 6-DoF pose diffusion.}
\label{fig3}
\end{figure}

AGPENet implements the downstream half of Eq.~\eqref{eq:factorization}. It retains the PointNet++/CLIP-conditioned affordance-pose setting of prior language-conditioned 3D grasping, but receives the semantic abstraction formed by the grounded 2D stage rather than a dense source-view map. It first establishes target-frame support and then uses that support to generate poses. Relative to 3DAPNet, we add text-guided point modulation before affordance matching and scale-specific modality fusion inside the denoiser. A PointNet++ encoder \cite{qi2017pointnet++} processes $X\in\mathbb{R}^{N\times3}$. Its first two levels sample 512 and 128 centroids with radii $(0.1,0.2,0.4)$ and $(0.4,0.8)$. Group-all yields a 1024-D global feature $c_X$, while feature propagation restores a 512-D descriptor $p_i$ for each point. CLIP maps $d$ to $e_d\in\mathbb{R}^{512}$.

\subsubsection{Point-level semantic re-grounding}
Text-guided attention localizes the coordinate-free condition over the target geometry:
\begin{equation}
a_i=\frac{\exp(q_d^\top k_i/\sqrt{d_a})}
{\sum_{n=1}^{N}\exp(q_d^\top k_n/\sqrt{d_a})},\qquad
\tilde p_i=p_i+a_iW_vp_i
\label{eq:3dattn}
\end{equation}
where $q_d=W_qe_d$ and $k_i=W_kp_i$. We formulate point-wise affordance prediction as foreground-background text matching. Let $e_1=e_d$ and let $e_0$ be the CLIP embedding of a background prompt. With learned inverse temperature $\gamma$,
\begin{equation}
s_{i,k}=\gamma\frac{\tilde p_i^\top e_k}
{\|\tilde p_i\|_2\|e_k\|_2},\qquad k\in\{0,1\}
\end{equation}
For point labels $z_i\in\{0,1\}$, we use the re-grounding loss
\begin{equation}
\mathcal L_{\mathrm{aff}}=-\frac{1}{N}\sum_{i=1}^{N}
\log\frac{\exp(s_{i,z_i})}{\sum_{k=0}^{1}\exp(s_{i,k})}
\label{eq:laff}
\end{equation}
The resulting representation estimates where the evidence-derived semantics apply in $X$, pose generation maps this target-frame support to a distribution of task-compatible grasps.

\subsubsection{Adaptive diffusion over 6-DoF grasps}
AGPENet models the remaining multimodality of task-compatible poses. A grasp is $g_0=[q^\top,r^\top]^\top\in\mathbb{R}^{7}$, where $q\in\mathbb{S}^{3}$ is a unit quaternion and $r\in\mathbb{R}^{3}$ is the normalized-frame translation. We canonicalize quaternion signs before corruption and renormalize the quaternion subvector after each reverse update. We use Euclidean DDPM corruption followed by projection to $\mathbb S^3$, rather than intrinsic diffusion on $\mathrm{SO}(3)$. All AGPENet controls use the same pose representation. A uniformly sampled $t\in\{1,\ldots,T_d\}$ corrupts the pose as in \cite{ho2020denoising}
\begin{equation}
g_t=\sqrt{\bar\alpha_t}\,g_0+
\sqrt{1-\bar\alpha_t}\,\epsilon,
\qquad \epsilon\sim\mathcal N(0,I_7)
\label{eq:forwarddiff}
\end{equation}
The U-shaped MLP denoiser $\epsilon_\theta(g_t,c_X,e_d,t/T_d)$ contracts $7\!\rightarrow\!6\!\rightarrow\!4\!\rightarrow\!2$ and expands $2\!\rightarrow\!4\!\rightarrow\!6\!\rightarrow\!7$. Cloud, text, and time encoders produce matched features at $s\in\{2,4,6\}$, where modality-specific influence networks compute complementary channel-wise weights:
\begin{equation}
h_s=w_s^X\odot c_s+w_s^d\odot e_s,
\qquad w_s^X+w_s^d=\mathbf 1
\label{eq:adaptivefusion}
\end{equation}
The fused feature multiplicatively modulates the pose decoder, and the time embedding is added before the next upsampling block. Conditioning is therefore injected at multiple denoiser scales rather than only at the input.

Joint condition dropout enables classifier-free guidance \cite{ho2022classifier}. We train with
\begin{align}
\mathcal L_{\mathrm{pose}}&=\mathbb E_{g_0,t,\epsilon}
\big[\|\epsilon-\epsilon_\theta(g_t,c_X,e_d,t/T_d)\|_2^2\big]\\
\mathcal L_{3\mathrm D}&=\mathcal L_{\mathrm{aff}}+\mathcal L_{\mathrm{pose}}
\end{align}
At inference, conditional and unconditional predictions are combined as
\begin{equation}
\hat\epsilon_\theta=(1+\omega)\epsilon_\theta(g_t,c_X,e_d,t/T_d)
-\omega\epsilon_\theta(g_t,\varnothing,\varnothing,t/T_d)
\end{equation}
Starting from $g_{T_d}\sim\mathcal N(0,I_7)$, each reverse step is
\begin{equation}
g_{t-1}=\frac{1}{\sqrt{\alpha_t}}\left(
 g_t-\frac{1-\alpha_t}{\sqrt{1-\bar\alpha_t}}\hat\epsilon_\theta
 \right)+\sqrt{\beta_t}z
\end{equation}
where $z\sim\mathcal N(0,I_7)$ for $t>1$ and $z=0$ at the final step. Independent initial samples produce multiple candidates. Before execution, poses are transformed to the camera frame, filtered for collision clearance and inverse-kinematic reachability, and ranked by the fixed affordance-support/geometric-feasibility rule applied throughout evaluation. Filtering thresholds, ranking parameters, sampling budgets, and planner settings are fixed before the paired robot trials and remain identical across formation variants.

\section{Experiments}

The experiments follow the interface claims. This organization follows the two-stage design: the offline controls isolate condition formation and downstream re-grounding, while the robot trials test how those choices propagate through execution. Sec.~IV-B separates semantic correctness, spatial support, and selector identity. Sec.~IV-C tests 3D re-grounding under the 3DAP protocol, Sec.~IV-D isolates AGPENet mechanisms, and Sec.~IV-E tests whether formation choices propagate through an identical downstream pipeline to matched robot outcomes.

\subsection{Experimental Protocol}

\textbf{2D data and optimization.}
We use InstructPart \cite{wan2025instructpart}, which provides RGB images, binary part masks, task instructions, and affordance-part labels. DeepSeek-V4-Pro generates five equivalent phrasings per instruction for offline expansion only, object instances are split before expansion, and no LLM is queried during training or deployment. Images and masks are resized to $224\times224$ with synchronized geometric and photometric augmentation. The CLIP text encoder is frozen. We optimize the selected visual CLIP layers and remaining 2D modules with AdamW, batch size 8, and weight decay 0.05. Learning rates are $8\times10^{-5}$ for decoder/CAM, $3\times10^{-5}$ for the high-resolution encoder, and $5\times10^{-6}$ for CLIP vision/text projection. Training runs for up to 300 epochs with seed 42. Loss weights are $\lambda_{\rm cls}=0.02$, $\lambda_{\rm seg}=1.1$, $\lambda_{\rm cam}=0.05$, $\lambda_{\rm cons}=0.03$, $\lambda_b=0.06$, and $\lambda_{\rm ds}=0.15$.

\textbf{Matched 2D coupling controls.}
Two matched controls isolate the properties of grounded formation. Both use the same split, backbone, augmentations, and spatial heads. \emph{CAM selector, cls-only} keeps Eq.~\eqref{eq:semantic_interface} but sets $\lambda_{\rm seg}=\lambda_{\rm cam}=\lambda_{\rm cons}=0$, testing spatial regularization of the CAM-derived selector. \emph{Decoupled multi-task} restores all four losses but transfers the output of an independent linear classifier on globally pooled $F^{\rm att}$. Full and Decoupled therefore receive identical spatial supervision, only Full derives the transmitted symbol from the supervised class-evidence field.

\textbf{3D data, training, and conditioning controls.}
Following 3DAP \cite{nguyen2024language}, we split dataset 70\%/10\%/20\% before expansion into 2048-point records containing point labels, affordance text, and one compatible 6-DoF pose. AGPENet trains for 200 epochs with Adam, batch size 32, learning rate $10^{-3}$, and weight decay $10^{-5}$. Diffusion uses 100 steps ($T_d=100$), linear $\beta\in[10^{-4},0.02]$, 0.1 joint condition dropout, and $\omega=0.2$, taking only $\sim$0.18\,s per grasp generation batch on an NVIDIA RTX 3090 GPU.

For Table~\ref{tab:comparison}, \emph{common protocol} means shared data and evaluation, not identical optimization across heterogeneous architectures. We use the 3DAP object split, 2048-point input, affordance-text conditions, and published metrics. For mESM and mCR, 200 poses are evaluated per affordance/object pair, matching 3DAP \cite{nguyen2024language}. OpenAD, 6D-GraspNet, and 6D-TGD are benchmark reference rows, 3DAPNet and AGPENet share the 3DAP data, metrics, and 200-pose test budget. This comparison asks whether the downstream endpoint can establish geometric support and poses from text alone under the supplied-text protocol. Claims about individual AGPENet mechanisms rely on the fully matched controls in Table~\ref{tab:ablation_3d}.

For the matched controls, \emph{Single injection} concatenates projected cloud, text, and timestep features once at the denoiser input. \emph{Hierarchical fixed} injects them at the same decoder scales as Full with $w_s^X=w_s^d=0.5$, and \emph{Adaptive hierarchical} follows Eq.~\eqref{eq:adaptivefusion}. All controls share the denoiser, timestep encoding, pose representation, optimizer schedule, sampling budget, and model selection. We report Top-1, IoU, Dice, and CAM-IoU in 2D, and mIoU, Acc, mAcc, mESM ($\downarrow$), and mCR ($\uparrow$) in 3D.

\textbf{Real-robot protocol and paired statistics.}
Trials use a UR3, an end-effector-mounted RealSense D435i, and a Robotiq 2F-85 for knife handover, mug handover, bottle carry, and cola-can lift. For each task, we replay ten reachable planar-position/yaw configurations with \emph{Classification only}, \emph{Decoupled multi-task}, and \emph{Full}, yielding 40 matched trials per strategy. Classification only and Full share the CAM-derived selector, whereas Decoupled and Full receive identical spatial losses but differ in selector coupling. At deployment, the D435i first captures the scene point cloud. A VoxelNet-based 3D detector \cite{zhou2018voxelnet} localizes the target, points in the detected 3D target region are retained while table/background points are discarded, and the resulting object cluster is sampled to 2,048 XYZ points to form $X$. Thus target geometry is obtained automatically rather than provided as an oracle, affordance selection remains instruction-conditioned. Before AGPENet, \emph{condition accuracy} checks whether $\rho(\hat y)$ matches the task-valid affordance-part label. Semantic success requires at least 80\% valid finger contacts (and none in the protected handover region), physical success a 10\,cm lift held for 3\,s, and end-to-end success additionally a valid motion plan. For the two handover-labeled tasks, these criteria evaluate \emph{handover-conditioned grasp selection and pickup}: the robot must avoid the region reserved for a recipient, but an actual person-to-person transfer is outside the evaluated single-grasp scope. All downstream filtering, ranking, planning, and execution rules are fixed. We use two-sided exact McNemar tests with a Bonferroni threshold $0.05/4=0.0125$.

\subsection{Is the Selected 2D Condition Spatially Grounded?}

\begin{table}[t]
\centering
\footnotesize
\caption{Controlled ablation of 2D condition formation. Decoupled multi-task receives the same spatial supervision as Full but transfers the output of an independent classifier.}
\label{tab:ablation_2d_affordance}
\resizebox{\columnwidth}{!}{%
\begin{tabular}{lcccc}
\toprule
\textbf{Method} & \textbf{Top-1} $\uparrow$ & \textbf{IoU} $\uparrow$ & \textbf{Dice} $\uparrow$ & \textbf{CAM-IoU} $\uparrow$ \\
\midrule
w/o Paraphrase Expansion & 99.9 & 88.0 & 92.4 & 35.3 \\
w/o Cross-Attention      & 61.0 & 51.2 & 60.6 & 32.0 \\
w/o High-Resolution      & 99.9 & 86.4 & 91.5 & 20.0 \\
CAM Selector, $\mathcal L_{\rm cls}$ only & 99.5 & - & - & 19.5 \\
Decoupled Multi-task     & 99.9 & \underline{94.8} & \underline{97.1} & \underline{35.8} \\
\midrule
\textbf{Full Model}      & \textbf{99.9} & \textbf{95.0} & \textbf{97.2} & \textbf{36.0} \\
\bottomrule
\end{tabular}}
\end{table}

Table~\ref{tab:ablation_2d_affordance} first separates semantic correctness from spatial support. Removing the high-resolution stream leaves Top-1 at 99.9\% but reduces IoU from 95.0\% to 86.4\% and CAM-IoU from 36.0\% to 20.0\%. Removing paraphrase expansion likewise leaves Top-1 saturated while reducing IoU and Dice. Without cross-modal attention, Top-1 falls to 61.0\%, and localization also degrades. High category accuracy therefore is not sufficient to characterize how the condition was formed, spatial metrics reveal changes that Top-1 misses. The near-saturated Top-1 values are not the intended gain: models can predict the same symbol almost equally often while relying on evidence fields with very different spatial support.

The matched controls test grounded formation directly. \emph{CAM selector, cls-only} reaches 99.5\% Top-1 but only 19.5\% CAM-IoU, showing that semantic correctness can coexist with weakly localized selection evidence. \emph{Decoupled multi-task} restores the same spatial objectives as Full and nearly matches its 2D scores (35.8\% versus 36.0\% CAM-IoU), but transfers the output of an independent classifier. This pair holds spatial supervision fixed but changes only the source of the transmitted decision, the robot study tests whether that distinction matters at deployment. The key comparison is thus not ``spatial supervision versus no spatial supervision,'' but whether the supervised spatial field itself participates in the discrete decision that crosses the stage boundary.

\begin{figure}[t]
\centering
\includegraphics[width=0.98\columnwidth]{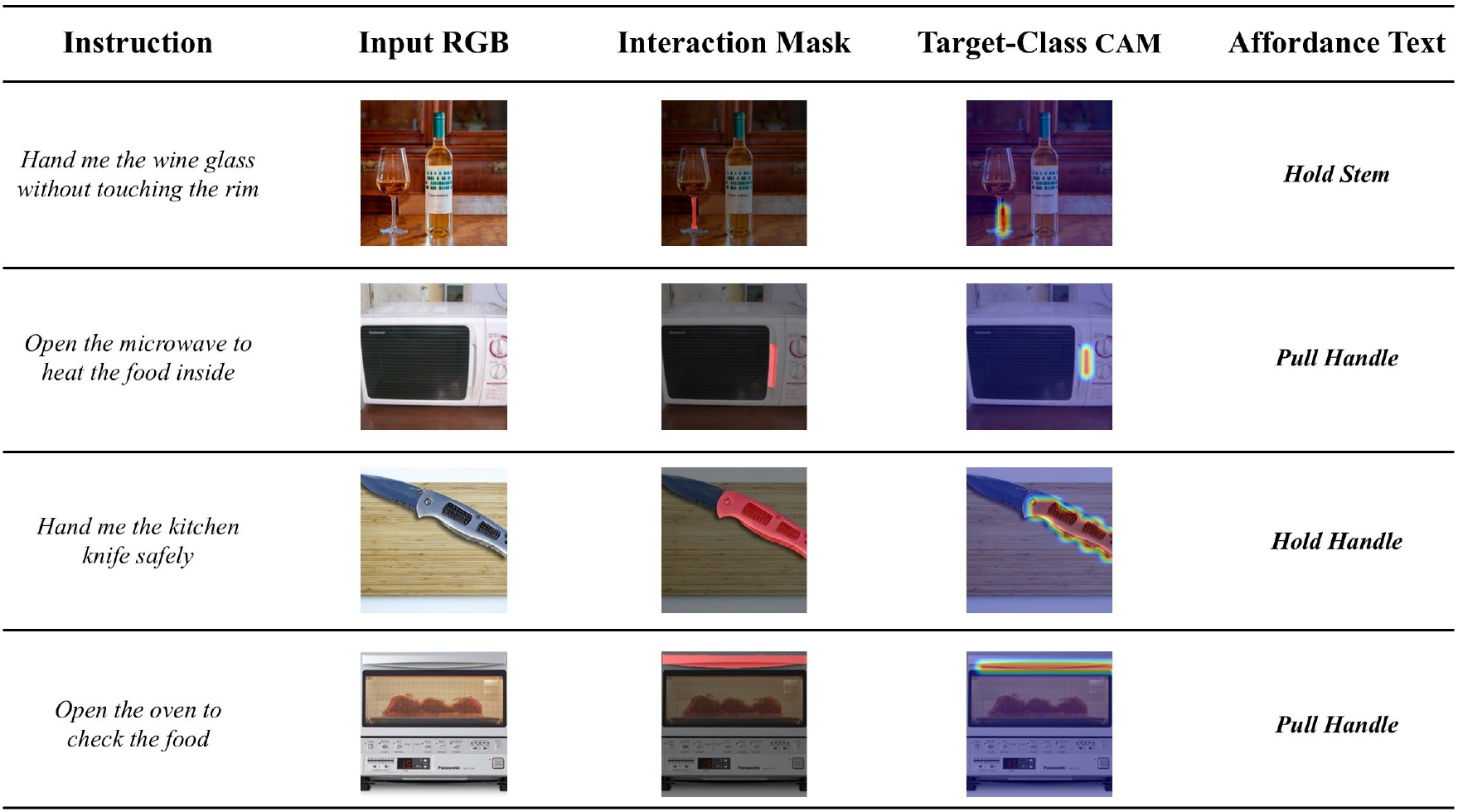}
\caption{Qualitative 2D condition formation. Interaction masks and target-class CAMs concentrate on the task-relevant region associated with the selected canonical affordance text.}
\label{fig4}
\end{figure}

Fig.~\ref{fig4} shows the qualitative behavior: interaction masks and target-class CAMs concentrate on task-relevant parts across different geometries. CAM-IoU measures discriminative evidence localization rather than a second segmentation output, complementing Top-1 by testing whether the Full selector.

\subsection{Can Coordinate-Free Text Be Re-grounded in 3D?}

\begin{table}[t]
\centering
\footnotesize
\caption{Protocol-aligned comparison using the 3DAP benchmark. External reference rows follow the same benchmark protocol. Pose metrics use 200 generated poses for each affordance/object pair. Fully matched AGPENet controls are reported in Table~\ref{tab:ablation_3d}.}
\label{tab:comparison}
\resizebox{\columnwidth}{!}{%
\begin{tabular}{lccccc}
\toprule
\textbf{Method} & \textbf{mIoU} $\uparrow$ & \textbf{Acc} $\uparrow$ & \textbf{mAcc} $\uparrow$ & \textbf{mESM} $\downarrow$ & \textbf{mCR (\%)} $\uparrow$ \\
\midrule
OpenAD \cite{nguyen2023open} & 55.20 & 58.89 & 58.22 & - & - \\
6D-GraspNet \cite{mousavian20196} & - & - & - & 0.373 & 22.81 \\
6D-TGD \cite{chen2022learning} & 55.38 & 60.14 & 57.99 & 0.219 & 30.10 \\
3DAPNet \cite{nguyen2024language} & \underline{56.18} & \underline{61.77} & \underline{59.26} & \underline{0.120} & \underline{44.63} \\
\textbf{AGPENet} & \textbf{58.88} & \textbf{70.79} & \textbf{68.66} & \textbf{0.099} & \textbf{57.07} \\
\bottomrule
\end{tabular}}
\end{table}

Table~\ref{tab:comparison} tests the downstream stage after an evidence-derived condition crosses the boundary without source-view coordinates. Under the aligned 3DAP protocol, AGPENet achieves the best value on every jointly reported metric. Relative to OpenAD, mIoU increases from 55.20 to 58.88 and mAcc from 58.22 to 68.66, relative to 3DAPNet, mAcc improves by 9.40 points. In the complete system, AGPENet receives the coordinate-free upstream condition and establishes its target-frame support without RGB, mask, or CAM. Because the benchmark supplies affordance text, these numbers validate the downstream realization of a semantic condition, they are not an end-to-end comparison of how different systems infer that condition from the original instruction.

The pose metrics show a larger margin. Relative to 3DAPNet, AGPENet reduces mESM from 0.120 to 0.099, a 17.5\% relative decrease, and raises mCR by 12.44 points. Thus, an evidence-derived yet coordinate-free condition can support point-level grounding and task-compatible pose generation. Table~\ref{tab:ablation_3d} isolates the responsible AGPENet mechanisms.

\begin{figure}[t]
\centering
\includegraphics[width=0.98\columnwidth]{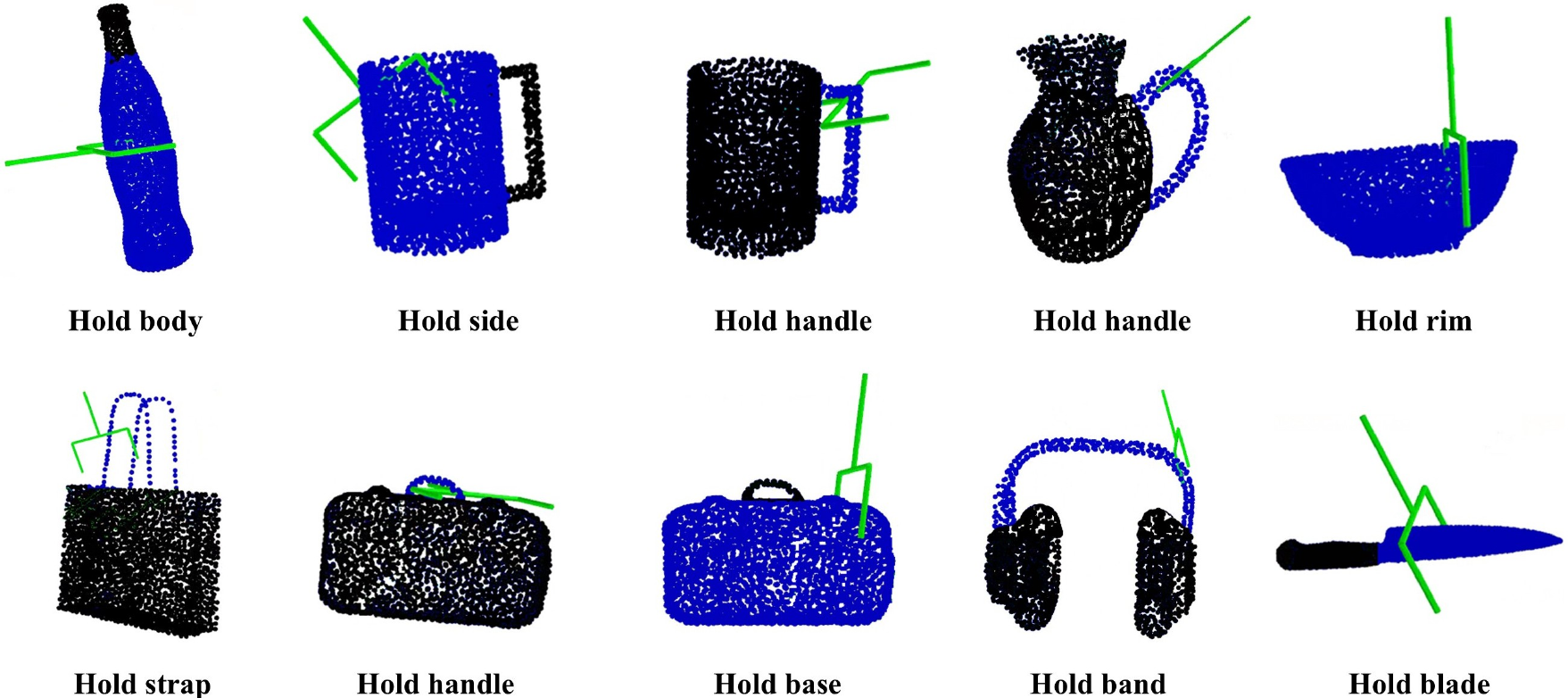}
\caption{Task-conditioned 3D re-grounding and generated grasps. Blue points indicate predicted interaction regions, black points indicate the remaining surface, and green lines denote generated gripper poses.}
\label{fig5}
\end{figure}

Fig.~\ref{fig5} visualizes target-frame re-grounding across ten object-action pairs. Although the canonical phrase carries no fixed source-view location, its support appears at different parts of the target geometry, and the generated grasp changes accordingly. The figure therefore illustrates re-grounding of transferred semantics rather than recovery of the upstream 2D mask.

\subsection{Which AGPENet Components Matter?}

\begin{table}[t]
\centering
\footnotesize
\caption{Controls for point-level re-grounding and diffusion conditioning. All conditioning variants retain timestep encoding.}
\label{tab:ablation_3d}
\resizebox{\columnwidth}{!}{%
\begin{tabular}{llcccc}
\toprule
\textbf{Component} & \textbf{Variant} & \textbf{mIoU} $\uparrow$ & \textbf{mAcc} $\uparrow$ & \textbf{mESM} $\downarrow$ & \textbf{mCR} $\uparrow$\\
\midrule
\multirow{2}{*}{Point Attention}
& w/o & 54.36 & 59.04 & 0.153 & 38.54 \\
& \textbf{with} & \textbf{58.88} & \textbf{68.66} & \textbf{0.099} & \textbf{57.07} \\
\midrule
\multirow{3}{*}{Conditioning}
& Single Injection & 57.2 & 65.8 & 0.118 & 51.2 \\
& Hierarchical Fixed & \underline{58.3} & \underline{67.9} & \underline{0.103} & \underline{55.1} \\
& \textbf{Adaptive Hierarchical} & \textbf{58.88} & \textbf{68.66} & \textbf{0.099} & \textbf{57.07} \\
\bottomrule
\end{tabular}}
\end{table}

Table~\ref{tab:ablation_3d} isolates the mechanisms used after coordinate-free transfer. Removing point attention reduces mIoU by 4.52 points and mAcc by 9.62 points, worsens mESM from 0.099 to 0.153, and lowers mCR by 18.53 points. With the pose representation, denoiser, optimizer, and sampling fixed, this joint degradation supports the downstream claim: explicit text-conditioned localization matters once the semantic condition reaches 3D without source-image coordinates.

The conditioning controls address the subsequent pose-generation step. Hierarchical Fixed raises mCR from 51.2\% to 55.1\% over Single Injection and improves every reported metric. Adaptive weighting adds another 1.97 mCR points and reaches the Full result. Within AGPENet, the larger gains come from point-level re-grounding and repeated conditioning across decoder scales, scale-specific adaptive weighting provides a smaller additional improvement. The results attribute the main downstream gain to explicit target-frame support, with adaptive fusion refining how that support and global semantics enter pose generation.

\subsection{Does Evidence-Selector Coupling Change Robot Outcomes?}

\begin{figure*}[t]
\centering
\includegraphics[width=0.96\textwidth]{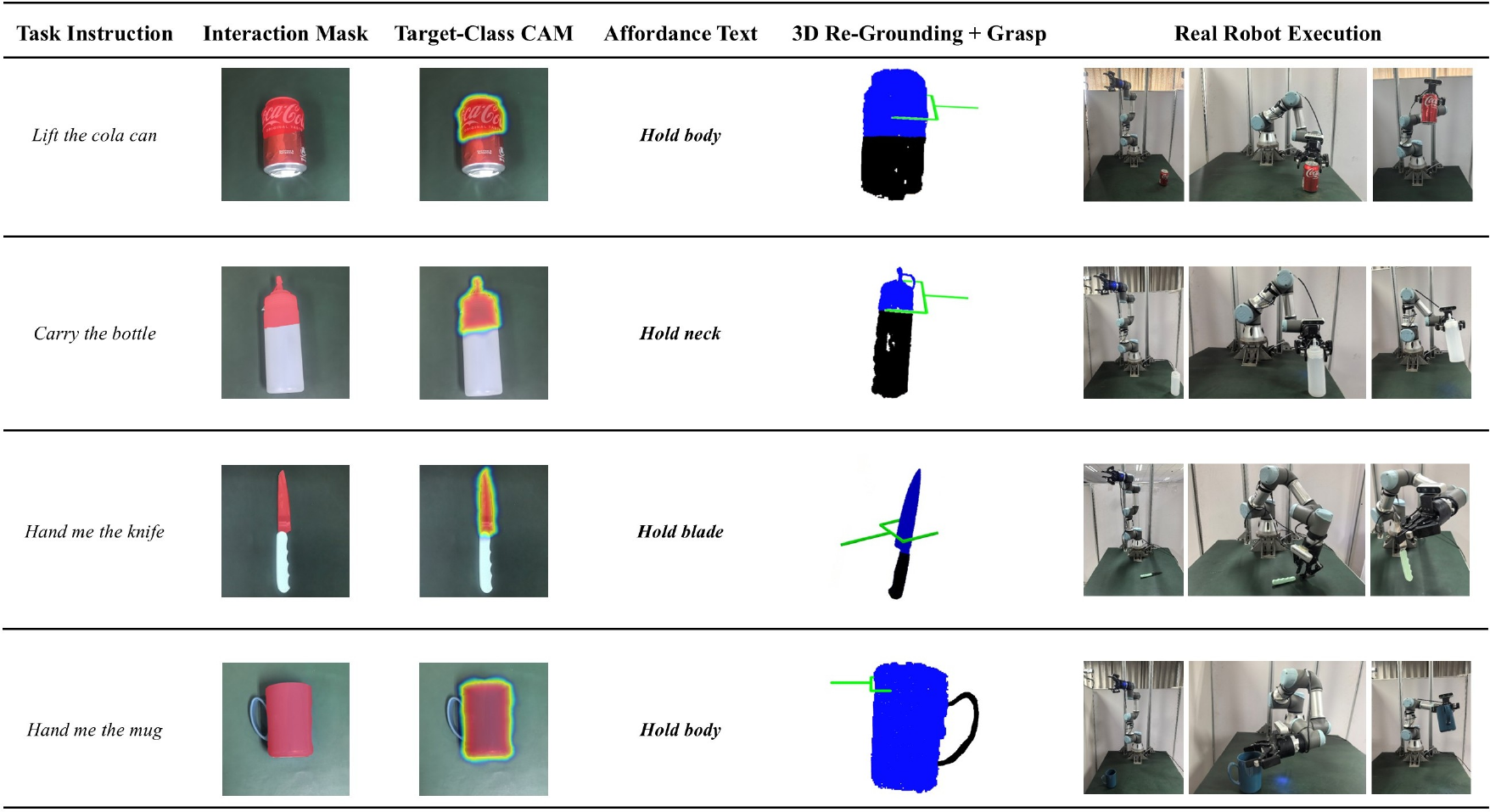}
\caption{Four robot tasks from instruction and 2D evidence through canonical text, 3D re-grounding, grasp selection, and execution.}
\label{fig6}
\end{figure*}

\begin{table*}[t]
\centering
\scriptsize
\caption{Matched real-robot results. Per-task cells report condition prediction / end-to-end success, aggregate outcomes include Wilson 95\% CIs and exact paired McNemar tests.}
\label{tab:robot_quantitative}
\renewcommand{\arraystretch}{0.98}
\setlength{\tabcolsep}{3.2pt}
\begin{tabular}{lccc@{\hspace{8pt}}lcccc}
\toprule
\multicolumn{4}{c}{\textbf{Per-task outcomes [Cond. / E2E]}} &
\multicolumn{5}{c}{\textbf{Aggregate outcomes and paired contrasts}} \\
\cmidrule(lr){1-4}\cmidrule(lr){5-9}
\textbf{Task} & \textbf{Cls. only} & \textbf{Decoupled} & \textbf{Full} &
\textbf{Formation / comparison} & \textbf{Cond. (95\% CI)} & \textbf{Semantic} & \textbf{Physical} & \textbf{End-to-end} \\
\midrule
Knife handover & 3/10 / 2/10 & \underline{8/10} / \underline{6/10} & \textbf{10/10} / \textbf{9/10} &
Classification only & 15/40 [24.2\%, 53.0\%] & 13/40 & 25/40 & 11/40 \\
Mug handover   & 3/10 / 2/10 & \underline{8/10} / \underline{6/10} & \textbf{10/10} / \textbf{9/10} &
Decoupled multi-task & \underline{32/40} [65.2\%, 89.5\%] & \underline{29/40} & \underline{26/40} & \underline{24/40} \\
Bottle carry   & 5/10 / 4/10 & \underline{8/10} / \underline{6/10} & \textbf{10/10} / \textbf{9/10} &
\textbf{Full} & \textbf{40/40} [91.2\%, 100\%] & \textbf{38/40} & \textbf{36/40} & \textbf{35/40} \\
Cola-can lift  & 4/10 / 3/10 & \underline{8/10} / \underline{6/10} & \textbf{10/10} / \textbf{8/10} &
Full vs.\ Classification only: $b/c$ & 25/0 & 27/2 & 13/2 & 25/1 \\
\textbf{All tasks} & 15/40 / 11/40 & \underline{32/40} / \underline{24/40} & \textbf{40/40} / \textbf{35/40} &
Full vs.\ Classification only: exact $p$ & $5.96\!\times\!10^{-8}$ & $1.62\!\times\!10^{-6}$ & $0.0074$ & $8.05\!\times\!10^{-7}$ \\
& & & &
Full vs.\ Decoupled: $b/c$ & 8/0 & 10/1 & 11/1 & 13/2 \\
& & & &
Full vs.\ Decoupled: exact $p$ & $7.8\!\times\!10^{-3}$ & $1.17\!\times\!10^{-2}$ & $6.3\!\times\!10^{-3}$ & $7.4\!\times\!10^{-3}$ \\
\bottomrule
\end{tabular}
\end{table*}

Full versus Classification only isolates spatial regularization of the CAM-derived selector: condition, semantic, physical, and end-to-end success rise from 37.5/32.5/62.5/27.5\% to 100/95.0/90.0/87.5\%, with all paired tests below the Bonferroni threshold. The narrower Full-versus-Decoupled comparison holds spatial supervision fixed while changing the selector. Decoupled reaches 32/40 (80.0\%) condition accuracy and 24/40 (60.0\%) end-to-end success, versus 40/40 (100\%) and 35/40 (87.5\%) for Full. Its eight condition errors are evenly distributed across tasks and were observed mainly under strong shadows or specular tabletop/metal reflections, a pattern consistent with greater robustness from tying the decision to localized evidence.

Conditioned on a correct affordance decision, end-to-end success is 11/15 (73.3\%) for Classification only, 24/32 (75.0\%) for Decoupled, and 35/40 (87.5\%) for Full. These conditional rates are descriptive rather than a paired causal comparison, because each strategy is correct on a different subset of configurations. They show that upstream condition errors explain a substantial part-but not necessarily all-of the aggregate gap, we do not attribute the remaining difference to selector coupling from these unequal subsets alone. The stronger evidence for the formation claim comes from the paired Full-versus-Decoupled comparison over all matched configurations: McNemar tests remain significant for condition, semantic, physical, and end-to-end outcomes ($p=0.0078,0.0117,0.0063,0.0074$).

\section{Discussion and Limitations}
Our results suggest that semantic correctness alone does not characterize how reliably an affordance condition transfers to robot execution. In our framework, task-relevant spatial evidence determines the selected affordance-part condition, while only its coordinate-free semantic identity is passed to the 3D stage and re-grounded on the target geometry. Decoupled and Full are nearly indistinguishable on the offline 2D benchmark yet differ markedly on the robot, indicating that offline Top-1 accuracy alone does not capture deployment robustness. The observed failures under strong shadows and reflections are consistent with the benefit of spatially anchored selection, although they do not by themselves identify a specific shortcut mechanism.

Our claims are intentionally narrower than choosing an optimal cross-stage representation. We do not establish that coordinate-free text is universally superior to calibrated masks or dense features. Table~\ref{tab:comparison} is a downstream supplied-text comparison, and the 27.5\%-87.5\% robot contrast is an internal matched ablation with a fixed downstream pipeline, rather than a margin over prior end-to-end systems.

The interface uses a predefined affordance-part vocabulary, a separately localized single target instance, and single-grasp tasks. The robot study varies reachable planar position and yaw, so it provides controlled evidence of cross-stage propagation rather than exhaustive 6-DoF environmental generalization. Within this scope, the experiments support grounded formation, evidence-selector coupling, and target-frame re-grounding.

\section{Conclusion and Future Work}
We presented spatially grounded affordance conditioning for instruction-guided 6-DoF grasping, providing an explicit semantic-to-geometric interface between task-level instructions and executable grasp generation. Spatially supervised evidence selects an action-resolvable affordance condition, while only its coordinate-free semantic identity is transferred and subsequently re-grounded on the target point cloud before diffusion-based pose generation. Protocol-aligned 3D comparisons, matched ablations, and 40 paired real-robot configurations support target-frame re-grounding and evidence-selector coupling. The full system achieves 87.5\% end-to-end success, demonstrating an effective route from task semantics to task-compatible 6-DoF grasp execution.

Future work will extend the current interface toward open-vocabulary condition formation and more complex settings with multiple or cluttered targets. We also plan to integrate the proposed grasp-level semantic-to-geometric interface into longer-horizon manipulation involving multiple interaction stages.

\bibliographystyle{IEEEtran}
\bibliography{ref}

\end{document}